\documentclass[11pt,letterpaper]{article}

\usepackage[T1]{fontenc}
\usepackage{lmodern}
\usepackage{microtype}
\usepackage[margin=0.85in]{geometry}
\usepackage{amsmath}
\usepackage{graphicx}
\usepackage{booktabs}
\usepackage{float}
\usepackage[font=small,labelfont=bf,justification=raggedright,
            singlelinecheck=false,labelsep=period]{caption}
\usepackage{xcolor}
\usepackage{xurl}
\definecolor{paperlink}{HTML}{245B84}
\usepackage[colorlinks=true,linkcolor=paperlink,citecolor=paperlink,
            urlcolor=paperlink]{hyperref}
\usepackage[numbers,sort&compress]{natbib}
\graphicspath{{figures/}}
\newcommand{\figref}[2][]{\hyperref[#2]{Figure~\ref*{#2}#1}}
\newcommand{\tabref}[1]{\hyperref[#1]{Table~\ref*{#1}}}
\newcommand{\secref}[1]{\hyperref[#1]{Section~\ref*{#1}}}
\newcommand{\code}[1]{\texttt{#1}}
\newcommand{\tablefont}{\fontsize{8.25}{9.6}\selectfont}

\title{Graph-Based Evidence Retrieval and System 1 Decisions for Insurance Question Answering in Persian and English}
\author{%
  \begin{tabular}{@{}c@{\hspace{2.1em}}c@{}}
    Mohammad Reza Rasouli Sadr & Maryam Abdolali \\[3pt]
    \small\href{mailto:mohammadrezarasoulisadr@gmail.com}{\nolinkurl{mohammadrezarasoulisadr@gmail.com}} &
    \small\href{mailto:maryam.abdolali@kntu.ac.ir}{\nolinkurl{maryam.abdolali@kntu.ac.ir}}%
  \end{tabular} \\[9pt]
  \small Department of Mathematics and Computer Science \\
  \small K. N. Toosi University of Technology%
}
\date{}
\hypersetup{pdftitle={Graph-Based Evidence Retrieval and System 1 Decisions for Insurance Question Answering in Persian and English},
            pdfauthor={Mohammad Reza Rasouli Sadr and Maryam Abdolali}}

\begin{document}
\maketitle

\begin{abstract}
Insurance question answering often requires combining coverage clauses, exclusions, and benefit tables. Building on prior work on cross-references in legal retrieval, we construct two evidence graphs for Iranian regulations and Singaporean policy wordings and develop a 400-question benchmark, with 200 questions per corpus.
We compare four retrieval-augmented generation pipelines. The baseline (P1) retrieves ten standalone passages. Graph expansion (P2) follows reviewed links from five retrieved passages to related provisions and tables. P3 adds confidence-gated branch routing, selecting a router for each corpus after comparing five System 1 models on both Persian and English questions. P4 uses a System 1 model to rerank ten expanded evidence units and retains four intact.
We report Primary Passage Recall (PPR), Complete Evidence Recall (CER), and Answer Accuracy (Acc.). Graph expansion improved Complete Evidence Recall by 28.5 and 28 percentage points in Persian and English, respectively, despite a decrease in Primary Passage Recall. These improvements were accompanied by substantial gains in answer accuracy, highlighting the importance of retrieving complementary evidence rather than isolated relevant passages. Human-written open-answer questions, the hardest group under the baseline, gained an average of 36 percentage points in Persian and 48 in English across the two answer models evaluated per corpus. Routing reduced total model-call cost relative to expansion alone. Reranking shortened prompts and improved Acc. for the selected English answerer, with Persian Acc. holding steady, but the additional ranking call increased total cost. The four-way comparison shows where each intervention mattered most: expansion improved answer quality, routing lowered cost, and reranking traded higher cost for a further gain in English Acc.
\end{abstract}

\section{Introduction}
\label{sec:introduction}

The evidence required to answer an insurance question often spans several provisions. A coverage clause may establish the general rule, an exclusion may qualify its application, and a benefit schedule may specify the amount payable. For retrieval-augmented generation (RAG), this creates a distinction between locating a relevant passage and recovering the evidence needed to apply the policy to a particular case.

A question from our Persian benchmark illustrates this distinction. A shop owner learns of a fire on the day it occurs and notifies the insurer eight days later. Article 23(1) of Iranian Insurance Regulation No.~21 requires notice within five days of learning of the incident. Article 27(2) permits the insurer to deny or reduce payment if a breach of the duties in Article 23 increases the loss or prejudices the insurer's rights. The scenario leaves those consequences unspecified \cite{iran-regulation-21}. The passage containing Article 27(2) is annotated as the primary passage because it gives the conditions under which late notice can affect payment. Retrieving that passage alone counts as a hit under Primary Passage Recall (PPR). Recovering the complete annotated evidence set also requires the passage containing Article 23(1), which establishes that the notice was late.

LegalBench-RAG evaluates the retrieval of precise supporting spans in legal documents \cite{pipitone2024legalbench}. NitiBench extends evaluation to questions supported by multiple legal sections, and its NitiLink component adds referenced sections to the answer context after initial retrieval \cite{akarajaradwong2025nitibench}. StrucChunk incorporates cross-references before embedding \cite{singh2026strucchunk}. Our approach shares NitiLink's use of post-retrieval expansion and applies it to insurance documents through reviewed graph links connecting clauses, exclusions, conditions, and structured benefit tables. Motivated by work on complementary evidence and context sufficiency \cite{mou2021evidence,joren2025sufficient}, we report PPR, Complete Evidence Recall (CER), and Answer Accuracy (Acc.) as separate outcomes.

We construct two evidence graphs from Iranian insurance regulations and Singaporean policy wordings and develop a benchmark of 400 questions, with 200 independently grounded in each corpus. Using a shared lexical and dense retrieval backbone with cross-encoder reranking, we compare four RAG pipelines. The \textbf{baseline (P1)} supplies the ten highest-ranked passages. \textbf{Graph expansion (P2)} follows reviewed links from the five highest-ranked passages to related clauses and tables. \textbf{Branch routing (P3)} adds a confidence gate before retrieval, restricting the search to the predicted insurance branch when confidence is high and using the full corpus otherwise. \textbf{Evidence reranking (P4)} expands ten passages after routing and retains the four highest-ranked evidence units intact. Building on metadata-based retrieval filtering and decision models that score predefined choices \cite{poliakov2024multimeta,li2026llmasjev}, we compare five System~1 models for branch prediction in both corpora and use a System~1 model to rank the expanded evidence units.

The evaluation addresses three research questions.

\begin{description}
    \item[\textbf{RQ1.}] How do PPR and answer-model choice relate to baseline Acc. across question types?
    \item[\textbf{RQ2.}] How do graph expansion, branch routing, and evidence reranking affect PPR, CER, Acc., and answer-prompt length?
    \item[\textbf{RQ3.}] To what extent can improved evidence retrieval compensate for lower baseline Acc. in a less expensive answer model once all model calls are counted?
\end{description}

Within each corpus, the comparison holds the source documents and questions fixed. Prompt length and model-call cost vary across the four configurations, so the results characterize the pipelines as deployed. Graph expansion increases CER and produces the largest gains in Acc., particularly on human-written open-answer questions. PPR decreases relative to the baseline. In the late-notice example, a complete evidence set contains both the notice deadline and the conditions under which late notice can affect payment. Routing lowers the cost of graph-expanded retrieval. Reranking further shortens answer prompts and improves Acc. for the selected English answer model, at a higher total model-call cost than routing alone. In Persian, pairing the reranked pipeline with a lower-scoring baseline answer model brings its Acc. close to that of the stronger model using graph expansion alone, at substantially lower cost. The resulting accuracy--cost trade-off depends on the retrieval pipeline and answer model jointly.

\section{Related Work}
\label{sec:related-work}

\textbf{Legal retrieval and evidence sufficiency.}
Retrieval-augmented generation conditions answer generation on retrieved source material \cite{lewis2020rag}. Beauchemin et al. applied RAG to question answering about Qu\'ebec automobile insurance \cite{beauchemin2024insurance}. In legal question answering, LegalBench-RAG evaluates retrieval of precise supporting spans, while NitiBench examines how section boundaries and cross-references affect retrieval \cite{pipitone2024legalbench,akarajaradwong2025nitibench}. StrucChunk incorporates summaries of cross-referenced provisions before embedding \cite{singh2026strucchunk}. Our approach follows reviewed links after initial retrieval, using each retrieved clause to locate related provisions and tables in their original form. Some insurance questions require combining a policy clause with a value from a benefit table, a form of reasoning over prose and tables also studied in financial question answering \cite{zhu2021tatqa}.

Work on complementary evidence and context sufficiency motivates evaluating the retrieved material as a whole \cite{mou2021evidence,joren2025sufficient}. Terven et al. found that the retrieval configuration with the best evidence coverage on textbook questions differed from the one with the highest answer accuracy \cite{terven2026scan}. We examine this relationship in insurance question answering using PPR, CER, and Acc.

\textbf{System 1 decisions in retrieval pipelines.}
Li and Wagle study how language models score predefined options and when fine-tuning improves those decisions \cite{li2026llmasjev}. Prior Jev studies have evaluated classification, recommendation reranking, and legal inference, including how the reranking interface affects performance \cite{deusser2026jev,lyu2026reranking,zhang2026legal,ebrahimi2026reproducibility}. In a different application, Li et al. trace the effect of a decision model on latency through the completion of an edge-service request \cite{li2026edge}. This system-level perspective is relevant to retrieval because an added decision call can change both the evidence available to the answer model and the cost of producing the answer.

We evaluate two such decisions in insurance RAG. We compare five System~1 models, including Jev, for branch routing in Persian and English, and use SubQ to rank expanded evidence units. We assess these stages through their effects on PPR, CER, Acc., prompt length, and total model-call cost.

\section{Corpora, Benchmark, and Evaluation}
\label{sec:benchmark}

\subsection{Corpora and Operational Knowledge Graphs}
\label{sec:corpora}

We construct two corpora covering the same nine insurance branches. The Persian corpus comprises 20 regulations in force from the Central Insurance of Iran. The English corpus comprises 67 policy wordings from Etiqa Insurance Singapore. Because the corpora differ in jurisdiction and product scope, we compare pipelines within each corpus and interpret differences between corpora in light of both factors.

We segment the documents at article and policy-clause boundaries and preserve the original wording. The graphs represent document structure, links to structured tables, and relationships between provisions, including \code{COVERS}, \code{DEFINES}, \code{EXCLUDES}, \code{EXCEPTION\_TO}, \code{LIMITS}, \code{REQUIRES}, \code{REQUIRES\_\allowbreak{}CONDITION}, \code{REFERENCES}, \code{AMENDS}, and \code{MODIFIES}. We verify these links against the source documents. The search index contains prose passages. During graph expansion, the retriever can reach structured tables by following reviewed links from those passages. \tabref{tab:graph-inventory} summarizes the size and composition of the two graphs.

\begin{table}[H]
\centering
\caption{Summary statistics of the two operational knowledge graphs. The combined row sums the counts across graphs. Each graph represents the same nine insurance branches.}
\label{tab:graph-inventory}
\tablefont
\setlength{\tabcolsep}{3pt}
\renewcommand{\arraystretch}{1.26}
\begin{tabular*}{0.99\linewidth}{@{\extracolsep{\fill}}lrrrrrrr@{}}
\toprule
\textbf{Corpus} &
\textbf{Branches} &
\textbf{Documents} &
\textbf{Headings} &
\shortstack[r]{\textbf{Prose} \\ \textbf{Passages}} &
\textbf{Entities} &
\shortstack[r]{\textbf{Total} \\ \textbf{Nodes}} &
\shortstack[r]{\textbf{Edges} \\ \textbf{(Types)}} \\
\midrule
Persian regulations    & 9 & 20 & 69  & 492   & 742   & 1,385 & 3,532 (25) \\
English policy wordings & 9 & 67 & 300 & 3,546 & 3,431 & 7,612 & 20,122 (23) \\
\textbf{Combined} & \textbf{9} & \textbf{87} & \textbf{369} & \textbf{4,038} &
\textbf{4,173} & \textbf{8,997} & \textbf{23,654 (---)} \\
\bottomrule
\end{tabular*}
\end{table}

\subsection{Benchmark Design and Question Authorship}
\label{sec:questions}

The benchmark comprises 400 questions, equally distributed between Persian and English. For each language, questions are categorized along two dimensions: authorship (human-written or AI-generated) and response format (multiple-choice or open-ended), resulting in four groups of 50 questions each. Regardless of authorship, all questions, reference answers, and annotated evidence sets are verified against the source documents.

Closed-ended questions have a predefined set of possible answers.
Three formats require a binary judgment regarding basic coverage
(F1), an exclusion or exception (F2), or the validity of a
proposed amount or limit (F4). The fourth format (F3) requires
selecting one of five coverage statuses:
\code{COVERED\_\allowbreak{}UNCONDITIONAL},
\code{COVERED\_\allowbreak{}CONDITIONAL},
\code{EXCLUDED},
\code{DEPENDS\_\allowbreak{}ON\_\allowbreak{}CONTRACT\_\allowbreak{}TERMS},
or \code{INSUFFICIENT\_\allowbreak{}INFO}.
We distinguish this benchmark response format from the
\code{Choice} API used by decision models during retrieval.

Open-ended questions require the model to formulate a response
without predefined answer options. They involve calculating
an amount and presenting the main computational steps (F5),
identifying a benefit or percentage and specifying the applicable
conditions (F6), or explaining a disputed insurer decision by
applying the relevant rules and exceptions (F7).

\subsection{Evaluation Metrics and Comparison Conditions}
\label{sec:metrics}

We evaluate retrieval and answering separately. For a question \(q\), let \(E(q)\) denote the set of unique source items supplied to the answer model, \(p_q\) the annotated primary passage, and \(\mathcal{S}_q\) the collection of valid annotated evidence sets. We define
\[
H(q) = \mathbf{1}\{p_q \in E(q)\},
\qquad
C(q) = \mathbf{1}\{\exists S \in \mathcal{S}_q \text{ such that } S \subseteq E(q)\}.
\]
\textbf{Primary Passage Recall (PPR)} is the mean of \(H(q)\) over the evaluated questions, the proportion for which the answer model receives the annotated primary passage. For ranked-list diagnostics, PPR@\(k\) is the proportion of questions whose annotated primary passage appears among the top \(k\) retrieved passages.

\textbf{Complete Evidence Recall (CER)} is the mean of \(C(q)\) over the evaluated questions, the proportion for which the answer model receives every item in at least one valid annotated evidence set. This uses the complete-set criterion from FEVER and follows the per-question definition of complete-evidence recall in Dh\={a}r\={a} Bench \cite{thorne2018fever,nagendra2026dhara}. For example, retrieving a coverage clause may satisfy \(H(q)\), while satisfying \(C(q)\) may also require the applicable exclusion or benefit table.

We score choice questions against their reference labels and assess open answers using reference answers and question-specific rubrics. \textbf{Answer Accuracy (Acc.)} is the proportion of responses that receive full credit. Partially correct answers, incorrect answers, and abstentions receive zero under this metric.

All four pipelines use the same source documents and the same 200 questions within each corpus. We report the number of initial passages, the number of expanded evidence units retained where applicable, the number of unique source nodes supplied to the answer model, prompt length in characters, provider-reported input tokens, and model-call cost. \secref{sec:pipelines} specifies the retrieval and retention cutoffs. The pipelines differ in the evidence they supply and in the resources they use to assemble it, so the comparisons estimate the effects of the complete configurations.

\section{Retrieval Pipelines}
\label{sec:pipelines}

We compare four pipelines on the same 400 questions. P1 retrieves passages from the full
corpus. P2 uses those passages to find related evidence in the graph. P3 adds a model
that chooses where to search, and P4 adds a model that ranks the expanded evidence.
The experiments below explain how we chose the settings for each stage.

\subsection{Baseline RAG (P1) and Shared Retrieval Steps}
\label{sec:baseline}

\begin{figure}[H]
\centering
\includegraphics[width=.95\linewidth]{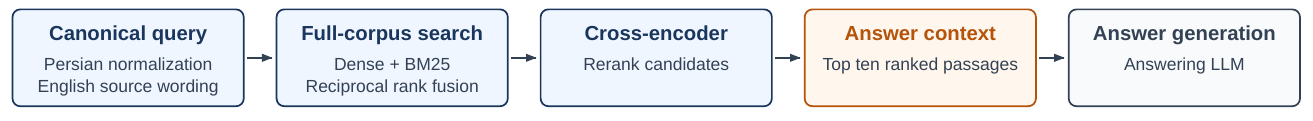}
\caption{P1 retrieves and reranks passages from the full corpus before answering.}
\label{fig:baseline-workflow}
\end{figure}

All four pipelines use the same question preprocessing, hybrid search, and cross-encoder reranking to rank candidate passages (\figref{fig:baseline-workflow}). In the baseline (P1), the answer-generation model receives the question and the ten highest-ranked passages from a search of the full corpus.

\textbf{Question wording.}
Persian question matching is sensitive to letter variants and half-spaces
\cite{hosseini2026pema}. We use Hazm to normalize both \cite{hazm}. We also tested whether rewriting
conversational questions would help the retriever match formal policy language
\cite{weller2024expansions,zheng2025legal}. We tested DadmaTools V2 for Persian
\cite{jafari2025dadmatools} and GPT-6 Luna for both languages. DadmaTools lowered PPR
in Persian. Luna's small gains did not justify the added time. We kept the
original question wording in both languages and retained character and spacing
normalization for Persian.

\textbf{Passage retrieval and ranking.}
We selected \code{BAAI/bge-m3} for Persian based on its performance on the legal subset of
cheRAGh \cite{qomsslab2026cheragh} and run it locally. For English, we use OpenAI's
\code{text-embedding-3-small}. We rank passages
by embedding cosine similarity and by BM25, then combine the two lists with reciprocal
rank fusion \cite{cormack2009rrf}. A passage receives a score of
\(\sum_j 1/(k+r_j)\), where \(r_j\) is its rank in list \(j\) and the sum includes the
lists that contain it. We tested \(k\) values from 10 to 100 and selected \(k=10\), which
gave the highest MRR in both languages. The cross-encoder \code{BAAI/bge-reranker-v2-m3}
then reranks up to 25 candidates from the combined list. It improved both PPR@5 and
PPR@10 in both languages (\tabref{tab:full-corpus-retrieval}).

\begin{table}[H]
\centering
\caption{Full-corpus retrieval before and after cross-encoder reranking. On a Tesla T4 in FP16, reranking took a mean of 0.538\,s in Persian and 0.964\,s in English.}
\label{tab:full-corpus-retrieval}
\tablefont
\setlength{\tabcolsep}{3pt}
\renewcommand{\arraystretch}{1.26}
\begin{tabular*}{0.86\linewidth}{@{\extracolsep{\fill}}lrrrrrr@{}}
\toprule
\textbf{Retrieval configuration} & \shortstack[r]{\textbf{FA} \\ \textbf{PPR@5}} & \shortstack[r]{\textbf{FA} \\ \textbf{PPR@10}} & \shortstack[r]{\textbf{FA} \\ \textbf{MRR}} & \shortstack[r]{\textbf{EN} \\ \textbf{PPR@5}} & \shortstack[r]{\textbf{EN} \\ \textbf{PPR@10}} & \shortstack[r]{\textbf{EN} \\ \textbf{MRR}} \\
\midrule
Hybrid RRF (\emph{k} = 10) & 70.5\% & 82.0\% & 0.529 & 59.0\% & 70.5\% & 0.461 \\
Hybrid RRF + cross-encoder & \textbf{79.5\%} & \textbf{88.5\%} & \textbf{0.562} & \textbf{65.5\%} & \textbf{75.0\%} & \textbf{0.463} \\
\bottomrule
\end{tabular*}
\end{table}

\subsection{Evidence-Expanded RAG (P2)}
\label{sec:expansion}

\begin{figure}[H]
\centering
\includegraphics[width=.95\linewidth]{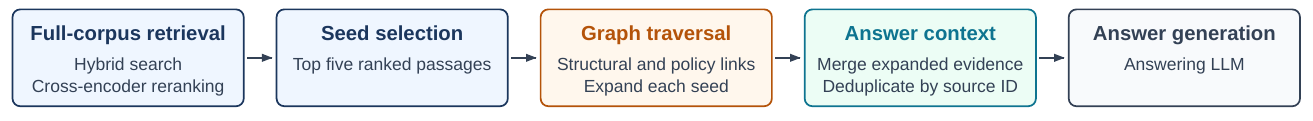}
\caption{P2 follows graph links from the five highest-ranked passages in the corpus and combines the evidence for the answer model.}
\label{fig:expansion-workflow}
\end{figure}

\textbf{Expanding passages.}
A clause may depend on a definition, an exception, or a benefit table elsewhere in the
document. P2 starts with the five highest-ranked passages from the full corpus. We call
these starting passages \emph{seeds}. P2 expands each seed separately and sends the
combined evidence to the answer model, keeping each source item once. Expanding just five
seeds more than tripled the mean number of answer input tokens relative to P1
(\figref[b--c]{fig:accuracy-and-tokens}), so we used five to limit prompt length.

\textbf{Graph links used for expansion.}
Starting from each seed, we recursively collect prose children through \code{CONTAINS}
and follow \code{CONTINUES\_WITH} in either direction. We track visited nodes to avoid
cycles. We also include immediate prose parents without continuing the search from
them. The search follows one hop in either direction along these policy links:
\code{EXCLUDES}, \code{EXCEPTION\_TO}, \code{REQUIRES\_\allowbreak{}CONDITION},
\code{LIMITS}, \code{DEFINES}, \code{REFERENCES}, \code{AMENDS}, \code{MODIFIES},
\code{COVERS}, \code{APPLIES\_TO}, \code{REQUIRES}, \code{EXEMPTS}, and
\code{PROHIBITS}. It resolves \code{MENTIONS} links through \code{DEFINES} and follows
reviewed links to related tables. A provision reached through a policy link is an
endpoint for policy-link traversal. Deduplication uses the source ID.

\textbf{Effect of expansion.}
Compared with using the same five passages as standalone evidence, expansion raised
PPR by 6.5 percentage points in Persian and 3.0 in English. In the
P1--P2 comparison, P1 supplies ten standalone passages. Across the two answer models
evaluated in each corpus, P2 raised Acc. over P1 by an average of 17.5
percentage points in Persian and 18.75 in English. The largest gains were on
\textbf{human-written open-answer questions}, at 36 and 48 percentage points,
respectively. In both corpora, the lower-scoring baseline model with P2 also
outperformed the best P1 model. We retained graph expansion and tested whether a narrower
search could improve PPR and CER and reduce prompt length.

\subsection{Branch-Routed RAG (P3)}
\label{sec:routing}

\begin{figure}[H]
\centering
\includegraphics[width=.95\linewidth]{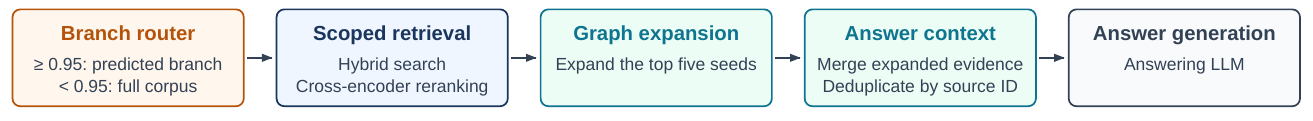}
\caption{P3 searches a predicted insurance branch when the router is confident and the full corpus otherwise.}
\label{fig:routing-workflow}
\end{figure}

\begin{figure}[H]
\centering
\includegraphics[width=.80\linewidth]{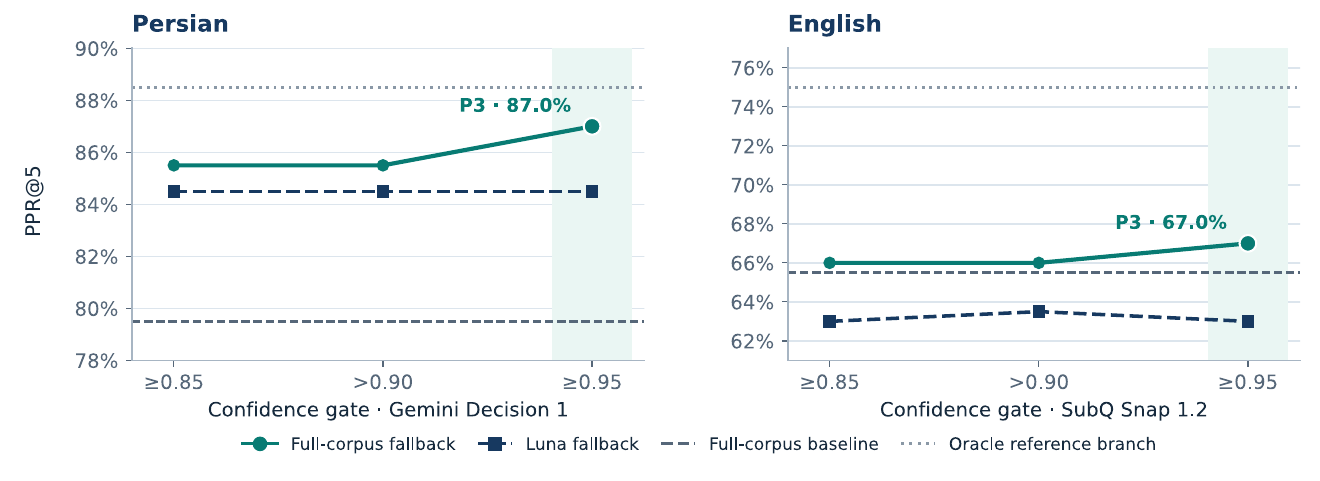}
\caption{Post-reranker PPR@5 by confidence gate and fallback policy. The full-corpus and oracle
reference-branch baselines are shown for comparison.}
\label{fig:fallback-policies}
\end{figure}

\textbf{Choosing where to search.}
Insurance branches share vocabulary. For example, health, travel, and personal-accident
policies can all mention medical benefits. A full-corpus search can therefore return
passages from several branches for the same question. Prior work in Multi-Meta-RAG
improved multi-hop retrieval by using question-specific metadata to filter the search
\cite{poliakov2024multimeta}. We first tested the same idea using the annotated insurance
branch as an \emph{oracle}. Searching only that branch substantially improved PPR@5
after reranking in both corpora (\figref{fig:fallback-policies}).

\textbf{Comparing routers.}
We tested five System~1 models on both choice and open-answer questions in Persian and
English. Each model predicts an insurance branch and returns a confidence score.
\tabref{tab:branch-identification} shows classification accuracy and time, along with
how many predictions met the 0.95 threshold and how often those predictions were correct.
Gemini Decision~1 produced the most predictions at or above 0.95 in Persian. SubQ Snap~1.2
did so in English and had the highest overall English accuracy. In both corpora, some
incorrect predictions also met the threshold.

\begin{table}[H]
\centering
\caption{Branch prediction on 200 questions per corpus. The Accepted columns count predictions with confidence at least 0.95 and report accuracy among those predictions in parentheses.}
\label{tab:branch-identification}
\tablefont
\setlength{\tabcolsep}{3pt}
\renewcommand{\arraystretch}{1.26}
\begin{tabular*}{0.99\linewidth}{@{\extracolsep{\fill}}lrrrrrr@{}}
\toprule
\textbf{Decision Model} & \textbf{FA Acc (200q)} & \textbf{FA Time} & \shortstack[r]{\textbf{FA \ensuremath{\ge}0.95} \\ \textbf{Accepted (Acc)}} & \textbf{EN Acc (200q)} & \textbf{EN Time} & \shortstack[r]{\textbf{EN \ensuremath{\ge}0.95} \\ \textbf{Accepted (Acc)}} \\
\midrule
\code{typesafe/jev-1.14} & 92.0\% (184) & 0.687\,s & 154 (99.4\%) & 86.0\% (172) & 0.443\,s & 132 (94.7\%) \\
\code{gemini-decision-1} (\textbf{FA}) & 95.5\% (191) & 0.487\,s & \textbf{175} (98.9\%) & 86.5\% (173) & 0.467\,s & 138 (96.4\%) \\
\code{pplx-decider-flash-v1.3} & 94.0\% (188) & 0.331\,s & 147 (98.6\%) & 83.0\% (166) & 0.330\,s & 133 (94.7\%) \\
\code{pplx-decider-v1.3} & \textbf{96.0\%} (192) & 0.437\,s & 156 (99.4\%) & 84.5\% (169) & 0.460\,s & 137 (94.9\%) \\
\code{subq-snap-1.2} (\textbf{EN}) & 95.0\% (190) & 0.360\,s & 171 (98.8\%) & \textbf{87.0\%} (174) & 0.353\,s & \textbf{149} (94.0\%) \\
\bottomrule
\end{tabular*}
\end{table}

\begin{figure}[H]
\centering
\includegraphics[width=.80\linewidth]{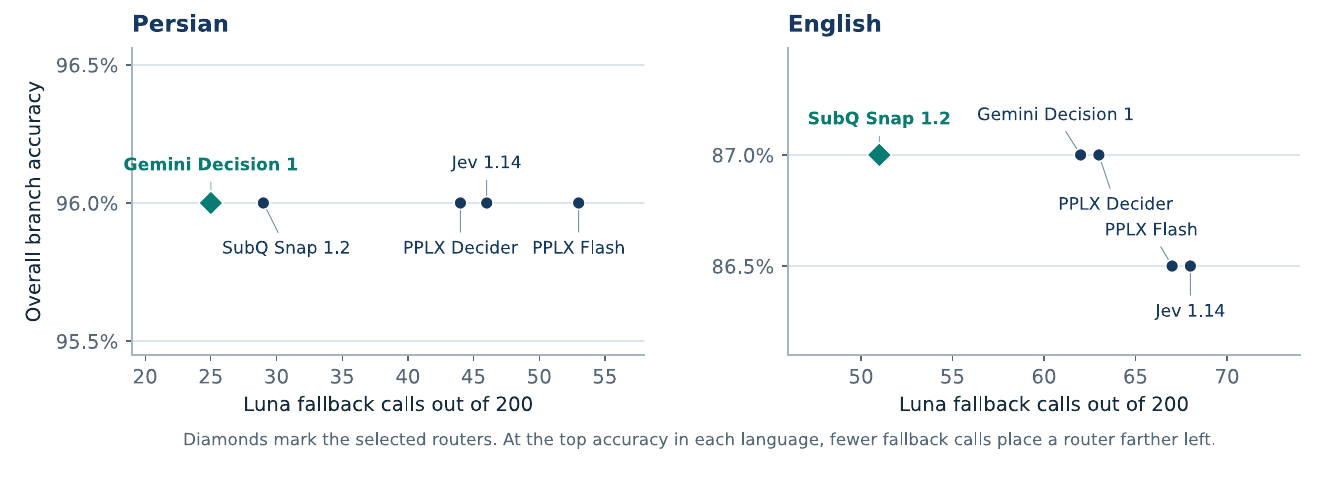}
\caption{Overall branch accuracy and Luna fallback calls at the selected confidence gate. Diamonds mark
the selected routers for Persian and English.}
\label{fig:router-selection}
\end{figure}

\textbf{Low-confidence predictions.}
We tested GPT-6 Luna and Claude Haiku 5.5 as second classifiers. Luna had higher
standalone branch accuracy in both languages, so we used it to compare the five routers
under the same fallback policy. With Luna handling scores below 0.95, Gemini Decision~1
tied for the highest Persian accuracy and needed the fewest fallback calls. SubQ Snap~1.2
did the same in English (\figref{fig:router-selection}). We selected these two routers
for the next experiment.

We then tested two ways to handle low-confidence predictions with the selected routers.
One calls Luna for a second branch prediction. The other searches the full corpus.
Across the settings we tested, full-corpus fallback at 0.95 gave the highest PPR@5
and saved a second model call (\figref{fig:fallback-policies}).

In the final P3 pipeline, Gemini Decision~1 routes Persian questions and SubQ Snap~1.2
routes English questions. P3 searches the predicted branch when the score is at least
0.95. At lower scores, it searches the full corpus. It then expands the five highest-ranked
passages using the same procedure as P2.

\subsection{Branch-Routed RAG with Evidence Reranking (P4)}
\label{sec:reranking}

\begin{figure}[H]
\centering
\includegraphics[width=.95\linewidth]{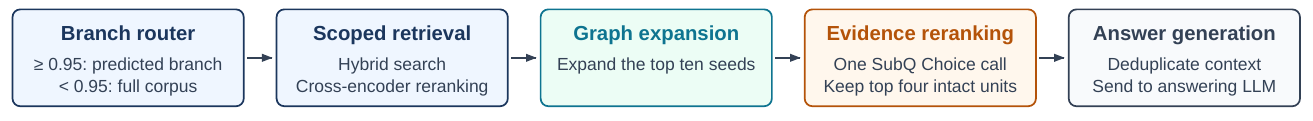}
\caption{P4 reranks the expanded evidence from routed retrieval before building the answer context.}
\label{fig:reranking-workflow}
\end{figure}

\textbf{Ranking expanded evidence.}
Yadav et al. group sentences and rerank those groups as candidate evidence for multi-hop
question answering \cite{yadav2021joint}. Our groups contain a seed passage and the
evidence reached through its graph links. P4 expands the ten highest-ranked passages
returned by routed search, giving passages ranked sixth through tenth a chance to
contribute evidence.

We use SubQ Snap~1.2 to score the ten units because it performed well in the
classification tests and had a higher token-per-minute limit than
Gemini Decision~1. For each question, SubQ sees all ten units, including any
repeated material, in one \code{Choice} request. The request asks which unit is most
useful for answering, taking into account relevance, whether the provisions apply, and
whether the unit contains the evidence needed. We rank the units by their returned
probabilities and break ties using the original passage order. We keep the highest-ranked
units intact and remove repeated source items when building the answer prompt.
The ranking call took a median of 1.265\,s in Persian and 1.110\,s in English. It used
an average of 35,632 and 44,599 input tokens per question, respectively.

\begin{table}[H]
\centering
\caption{PPR and prompt length on 200 questions per corpus. Each candidate pool is ranked once, and the same ranking is used for all cutoffs. Prompt length is measured in characters relative to P3 (23,212 in Persian and 54,962 in English). \figref{fig:retention-cutoff} also shows results for keeping one or two of ten units. Answer input tokens are available for the answering runs in P3 and P4 (\figref[b--c]{fig:accuracy-and-tokens}).}
\label{tab:retention-cutoffs}
\tablefont
\setlength{\tabcolsep}{3pt}
\renewcommand{\arraystretch}{1.26}
\begin{tabular*}{0.86\linewidth}{@{\extracolsep{\fill}}lrrrr@{}}
\toprule
\textbf{Pool \ensuremath{\to} Retained Units} & \textbf{FA PPR (\%)} & \textbf{EN PPR (\%)} & \shortstack[r]{\textbf{FA Prompt Size} \\ \textbf{vs. P3}} & \shortstack[r]{\textbf{EN Prompt Size} \\ \textbf{vs. P3}} \\
\midrule
P3 \textperiodcentered{} original five & 92.5 & 72.0 & 100.0\% & 100.0\% \\
Top-5 \ensuremath{\to} 4 & 92.5 & 71.0 & 92.1\% & 84.0\% \\
Top-5 \ensuremath{\to} 3 & 92.0 & 69.5 & 78.5\% & 64.8\% \\
Top-5 \ensuremath{\to} 2 & 90.5 & 64.0 & 61.2\% & 44.0\% \\
Top-5 \ensuremath{\to} 1 & 84.0 & 56.5 & 44.4\% & 22.5\% \\
Top-10 \ensuremath{\to} 5 & 95.0 & 76.5 & 105.5\% & 93.3\% \\
\textbf{Top-10 \ensuremath{\to} 4 (P4)} & \textbf{95.0} & \textbf{76.5} & \textbf{95.3\%} & \textbf{76.0\%} \\
Top-10 \ensuremath{\to} 3 & 94.5 & 74.0 & 77.7\% & 59.9\% \\
\bottomrule
\end{tabular*}
\end{table}

\begin{figure}[H]
\centering
\includegraphics[width=.80\linewidth]{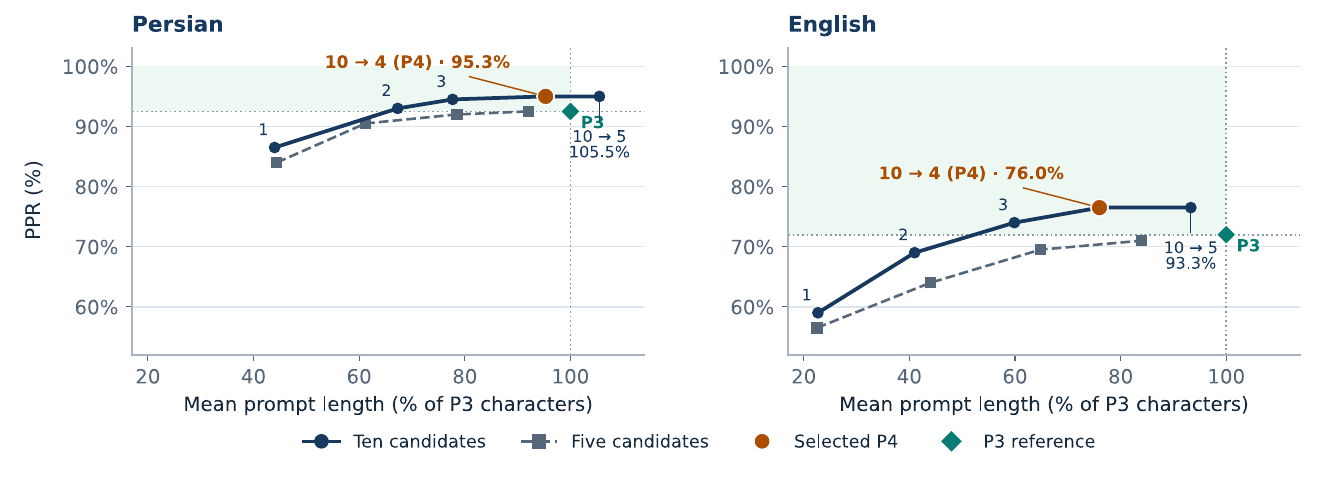}
\caption{PPR and prompt length for different numbers of retained units. The diamond marks P3. The shaded region contains settings with shorter prompts and higher PPR than P3.}
\label{fig:retention-cutoff}
\end{figure}

\textbf{Number of units to keep.}
Keeping fewer units from P3's original pool of five produced shorter prompts, with
PPR either holding steady or declining. A pool of ten allowed
the selector to improve PPR in both corpora. Keeping four
units gave the same PPR as keeping five, with shorter prompts
(\tabref{tab:retention-cutoffs}, \figref{fig:retention-cutoff}). We therefore used
ten candidates and kept four for the final answering runs.

\section{Results}
\label{sec:results}

All pipelines gave the answer models the same instructions. The models had to answer
using the retrieved policy or regulation excerpts and preserve details such as amounts,
deadlines, percentages, and units. They returned JSON with citations, a justification,
and an abstention flag. We set the temperature to 0 and the maximum output length to
4,096 tokens. All 800 responses per pipeline for the carried-forward models (as well as all 2,400 baseline responses in P1) passed strict JSON parsing.
Sections~\ref{sec:baseline-results}--\ref{sec:cross-model} address the three research
questions. \secref{sec:efficiency} compares model-call cost and latency across pipelines.

\subsection{Baseline Answer Accuracy by Model and Question Type (RQ1)}
\label{sec:baseline-results}

Under P1, PPR was higher in Persian, and Acc. varied
more across models. GPT-6.1 Sol had the highest overall Acc. in Persian, and
GLM-5.3 Flash led in English (\tabref{tab:baseline-accuracy}). We carried those models
forward for their respective corpora. We also retained DeepSeek V4 Flash as a
lower-scoring comparator because it had the lowest open-answer Acc. in both corpora.

\begin{table}[H]
\centering
\caption{P1 Answer Accuracy (Acc.) in Persian (FA) and English (EN). Each corpus contains 200 questions, split evenly between choice and open-answer questions. The two open-answer authorship groups contain 50 questions each.}
\label{tab:baseline-accuracy}
\tablefont
\setlength{\tabcolsep}{2.1pt}
\renewcommand{\arraystretch}{1.26}
\begin{tabular*}{0.99\linewidth}{@{\extracolsep{\fill}}lrrrrrrrrrr@{}}
\toprule
\textbf{Answering model} & \shortstack[r]{\textbf{FA} \\ \textbf{overall}} & \shortstack[r]{\textbf{FA} \\ \textbf{choice}} & \shortstack[r]{\textbf{FA} \\ \textbf{open}} & \shortstack[r]{\textbf{FA} \\ \textbf{AI open}} & \shortstack[r]{\textbf{FA} \\ \textbf{human open}} & \shortstack[r]{\textbf{EN} \\ \textbf{overall}} & \shortstack[r]{\textbf{EN} \\ \textbf{choice}} & \shortstack[r]{\textbf{EN} \\ \textbf{open}} & \shortstack[r]{\textbf{EN} \\ \textbf{AI open}} & \shortstack[r]{\textbf{EN} \\ \textbf{human open}} \\
\midrule
\code{gpt-6.1-sol} & \textbf{70.5\%} & 87\% & 54\% & 68\% & 40\% & 62.5\% & 74\% & 51\% & 80\% & 22\% \\
\code{grok-4.7} & 66.0\% & 82\% & 50\% & 66\% & 34\% & 63.0\% & 70\% & 56\% & 80\% & 32\% \\
\code{gpt-6.1-terra} & 66.0\% & 79\% & 53\% & 66\% & 40\% & 62.5\% & 70\% & 55\% & 82\% & 28\% \\
\code{gpt-6-luna} & 65.0\% & 79\% & 51\% & 68\% & 34\% & 61.0\% & 69\% & 53\% & 82\% & 24\% \\
\code{glm-5.3-flash} & 64.0\% & 75\% & 53\% & 64\% & 42\% & \textbf{63.5\%} & 72\% & 55\% & 80\% & 30\% \\
\code{deepseek-v4-flash} & 60.5\% & 73\% & 48\% & 60\% & 36\% & 62.0\% & 74\% & 50\% & 72\% & 28\% \\
\bottomrule
\end{tabular*}
\end{table}

P1 recovered the primary passage more often for AI-written questions than for
human-written questions in both corpora (\tabref{tab:baseline-recall}). On inspection,
AI-written questions appeared to use wording closer to the source, although we did not
measure wording overlap. For the models carried forward, \textbf{human-written
open-answer questions} had the lowest baseline Acc. of the four question groups
(\figref[c--f]{fig:recovery-and-accuracy}). Lower PPR on human-written questions and
lower Acc. on human-written open answers point to retrieval difficulty as one
possible contributor to the baseline gap.

\begin{table}[H]
\centering
\caption{P1 Primary Passage Recall (PPR) at ranks 5 and 10 after reranking. Each authorship group contains 100 questions per language.}
\label{tab:baseline-recall}
\tablefont
\setlength{\tabcolsep}{3pt}
\renewcommand{\arraystretch}{1.26}
\begin{tabular*}{0.86\linewidth}{@{\extracolsep{\fill}}lrrrr@{}}
\toprule
\textbf{Question group} & \textbf{FA PPR@5} & \textbf{FA PPR@10} & \textbf{EN PPR@5} & \textbf{EN PPR@10} \\
\midrule
All questions & 79.5\% & 88.5\% & 65.5\% & 75.0\% \\
AI-written & 86.0\% & 93.0\% & 75.0\% & 83.0\% \\
Human-written & 73.0\% & 84.0\% & 56.0\% & 67.0\% \\
\bottomrule
\end{tabular*}
\end{table}

\subsection{Effects of Expansion, Routing, and Reranking (RQ2)}
\label{sec:pipeline-effects}

\begin{figure}[ht]
\centering
\includegraphics[width=.95\linewidth]{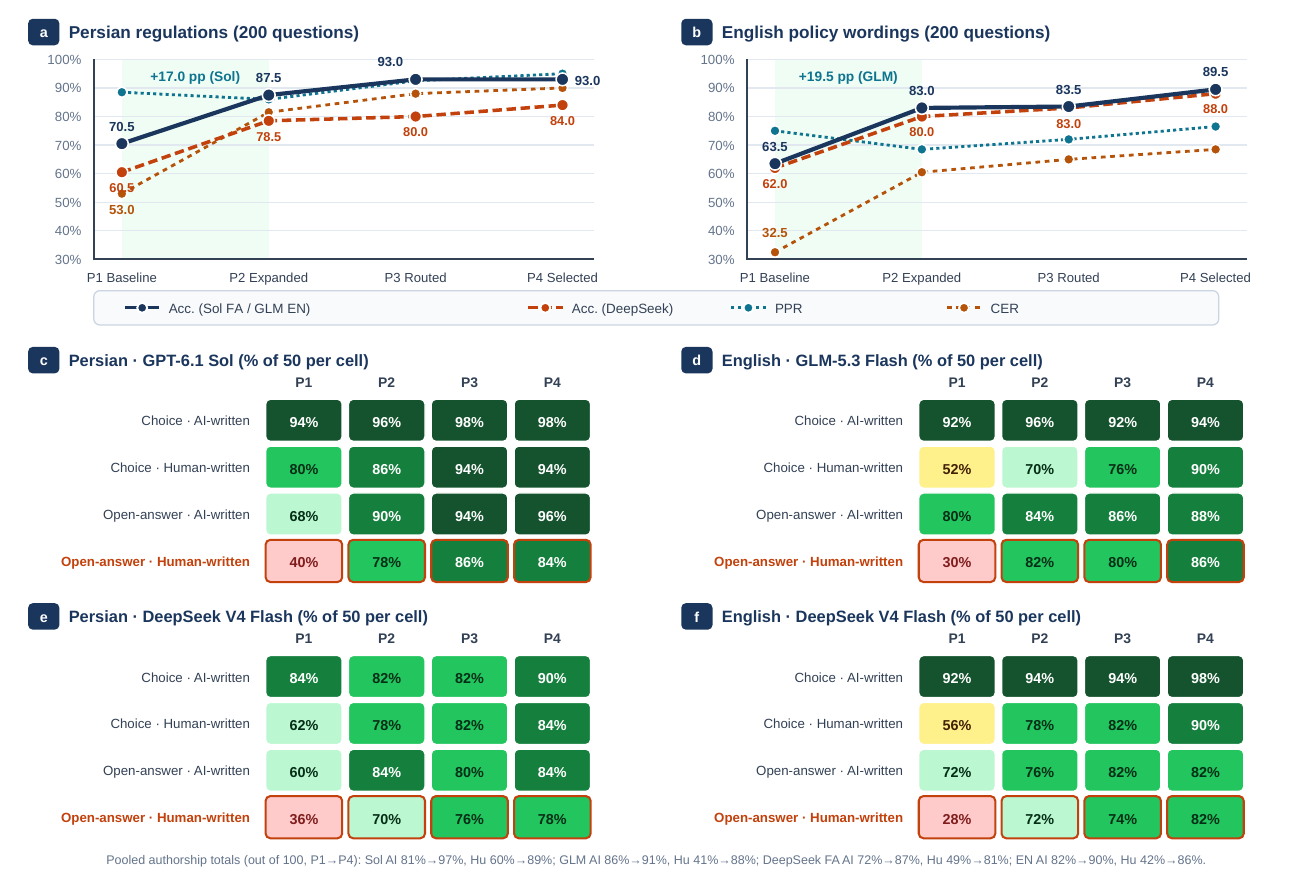}
\caption{PPR, CER, and Acc. across P1--P4 (a, b) and Acc. within
the 50-question authorship \ensuremath{\times} format cells for GPT-6.1 Sol, GLM-5.3 Flash, and DeepSeek
V4 Flash (c--f).}
\label{fig:recovery-and-accuracy}
\end{figure}

\tabref{tab:pipeline-results} and \figref{fig:recovery-and-accuracy} show how PPR, CER, and Acc. change from P1 to P4. \figref[b--c]{fig:accuracy-and-tokens}
reports the average number of input tokens sent to the answer models for each pipeline.

\begin{table}[H]
\centering
\caption{Primary Passage Recall (PPR), Complete Evidence Recall (CER), and Answer Accuracy (Acc.) on 200 questions per corpus. CER is reported for all four pipelines.}
\label{tab:pipeline-results}
\tablefont
\setlength{\tabcolsep}{2.1pt}
\renewcommand{\arraystretch}{1.26}
\begin{tabular*}{0.99\linewidth}{@{\extracolsep{\fill}}lrrrrrrrr@{}}
\toprule
& \multicolumn{4}{c}{\textbf{Persian}} & \multicolumn{4}{c@{}}{\textbf{English}} \\
\cmidrule(lr){2-5}\cmidrule(l){6-9}
\textbf{Pipeline} & \shortstack[r]{\textbf{PPR} \\ \textbf{(\%)}} & \shortstack[r]{\textbf{CER} \\ \textbf{(\%)}} & \shortstack[r]{\textbf{Sol} \\ \textbf{Acc. (\%)}} & \shortstack[r]{\textbf{DeepSeek} \\ \textbf{Acc. (\%)}} & \shortstack[r]{\textbf{PPR} \\ \textbf{(\%)}} & \shortstack[r]{\textbf{CER} \\ \textbf{(\%)}} & \shortstack[r]{\textbf{GLM} \\ \textbf{Acc. (\%)}} & \shortstack[r]{\textbf{DeepSeek} \\ \textbf{Acc. (\%)}} \\
\midrule
\textbf{P1 \textperiodcentered{} Baseline RAG} & 88.5 & 53.0 & 70.5 & 60.5 & 75.0 & 32.5 & 63.5 & 62.0 \\
\textbf{P2 \textperiodcentered{} Evidence-expanded} & 86.0 & 81.5 & 87.5 & 78.5 & 68.5 & 60.5 & 83.0 & 80.0 \\
\textbf{P3 \textperiodcentered{} Branch-routed} & 92.5 & 88.0 & \textbf{93.0} & 80.0 & 72.0 & 65.0 & 83.5 & 83.0 \\
\textbf{P4 \textperiodcentered{} Evidence-reranked} & \textbf{95.0} & \textbf{90.0} & \textbf{93.0} & \textbf{84.0} & \textbf{76.5} & \textbf{68.5} & \textbf{89.5} & \textbf{88.0} \\
\bottomrule
\end{tabular*}
\end{table}

\textbf{Graph expansion (P1 to P2).}
Across all model--corpus pairs in \tabref{tab:pipeline-results}, the move from ten
standalone passages to five passages expanded through the graph produced the largest
gains in Acc. \textbf{Human-written open-answer questions showed the
largest gains} (\figref[c--f]{fig:recovery-and-accuracy}). The expanded prompts were
longer, and CER rose from 53.0\% to 81.5\% in Persian and from 32.5\% to 60.5\% in
English. PPR fell by 2.5 and 6.5 percentage points, respectively
(\tabref{tab:pipeline-results}).

\textbf{Branch routing (P2 to P3).}
Searching the predicted branch for high-confidence questions improved both PPR and CER and reduced the number of input tokens sent to the answer model.
The mean number of unique source nodes in the prompt fell from 11.95 to 11.07 in
Persian and from 20.90 to 19.05 in English. Acc. improved in both corpora.
The largest gain at this step was for GPT-6.1 Sol in Persian.

\textbf{Evidence reranking (P3 to P4).}
P4 ranked a larger pool of expanded units and passed four to the answer model.
Both PPR and CER improved, and answer prompts were shorter. The mean
number of unique source nodes fell to 9.66 in Persian and 15.28 in English. GLM-5.3
Flash improved in English, and DeepSeek V4 Flash improved in both corpora. GPT-6.1
Sol's overall Persian Acc. held at 93.0\%.

The gap in Acc. between AI-written and human-written questions narrowed, with
especially large gains for GLM-5.3 Flash on human-written English questions
(\figref[c--f]{fig:recovery-and-accuracy}). For those questions, P4 matched P1 on
PPR and gave more correct answers in both the choice and open-answer
formats. Across all English P4 questions, GLM earned full credit on more questions
than the retriever supplied with a complete annotated evidence set
(\tabref{tab:pipeline-results}). 

\subsection{Answer Accuracy and Cost with a Lower-Scoring Answer Model (RQ3)}
\label{sec:cross-model}

\begin{figure}[H]
\centering
\includegraphics[width=.95\linewidth]{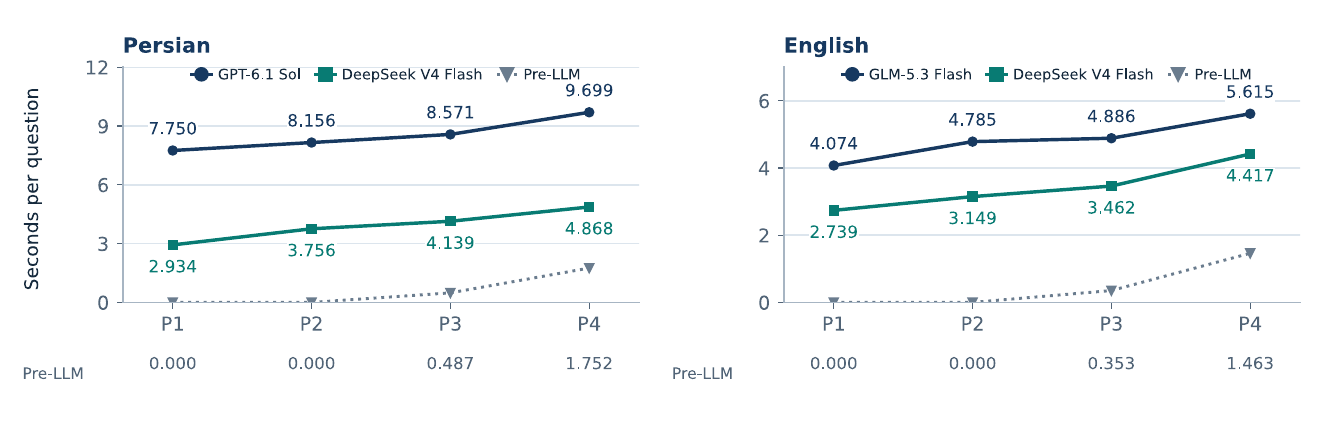}
\caption{Estimated model-call time per question, in seconds. The total includes answering. Time spent on calls before answering is shared across answer models within each corpus and pipeline.}
\label{fig:model-call-time}
\end{figure}

We compare DeepSeek V4 Flash with P4 against the highest-scoring baseline model in
each corpus with P2 (\tabref{tab:cross-model-comparison},
\figref[a]{fig:accuracy-and-tokens}). This comparison tests how close a model with
lower baseline Acc. can get when it receives reranked evidence, and what the
complete system costs. \figref[b--c]{fig:accuracy-and-tokens} reports input tokens,
\figref{fig:model-call-cost} reports model-call cost, and
\figref{fig:model-call-time} reports estimated model-call latency.

\begin{table}[H]
\centering
\caption{DeepSeek V4 Flash with P4 compared with the highest-scoring baseline model in each corpus using P2. Open-answer Acc. combines the 50 AI-written and 50 human-written open-answer questions.}
\label{tab:cross-model-comparison}
\tablefont
\setlength{\tabcolsep}{3pt}
\renewcommand{\arraystretch}{1.26}
\begin{tabular*}{0.99\linewidth}{@{\extracolsep{\fill}}lrrrrr@{}}
\toprule
\textbf{Answering System} & \shortstack[r]{\textbf{Overall Acc.} \\ \textbf{(200q)}} & \shortstack[r]{\textbf{Choice Acc.} \\ \textbf{(100q)}} & \shortstack[r]{\textbf{Open-Answer Acc.} \\ \textbf{(Derived, 100q)}} & \shortstack[r]{\textbf{Model-Call Cost} \\ \textbf{/ 1k}} & \shortstack[r]{\textbf{Combined Time} \\ \textbf{/ q}} \\
\midrule
\multicolumn{6}{@{}l}{\textbf{Persian}} \\
P2 \code{gpt-6.1-sol} & \textbf{87.5\%} (175) & \textbf{91\%} (91) & \textbf{84\%} (45 + 39) & \$26.809 & 8.156\,s \\
P4 \code{deepseek-v4-flash} & 84.0\% (168) & 87\% (87) & 81\% (42 + 39) & \textbf{\$3.192} (\ensuremath{-}88.1\%) & \textbf{4.868\,s} (\ensuremath{-}40.3\%) \\
\addlinespace
\multicolumn{6}{@{}l}{\textbf{English}} \\
P2 \code{glm-5.3-flash} & 83.0\% (166) & 83\% (83) & \textbf{83\%} (42 + 41) & \textbf{\$3.786} & 4.785\,s \\
P4 \code{deepseek-v4-flash} & \textbf{88.0\%} (176) & \textbf{94\%} (94) & 82\% (41 + 41) & \$4.133 (+9.2\%) & \textbf{4.417\,s} (\ensuremath{-}7.7\%) \\
\bottomrule
\end{tabular*}
\end{table}

In Persian, DeepSeek with P4 reached 84.0\% overall Acc., compared with 87.5\%
for Sol with P2. Its model-call cost was 88.1\% lower, and its estimated model-call
time was 40.3\% lower. In English, DeepSeek with P4 gained five points overall over
GLM with P2, driven by higher choice-question Acc. Its open-answer Acc.
was one point lower. Estimated model-call time fell by 7.7\%, while cost rose by
9.2\% (\tabref{tab:cross-model-comparison}, \figref[a]{fig:accuracy-and-tokens}).
These differences reflect changes in both the pipeline and the answer model.

\begin{figure}[H]
\centering
\includegraphics[width=.95\linewidth]{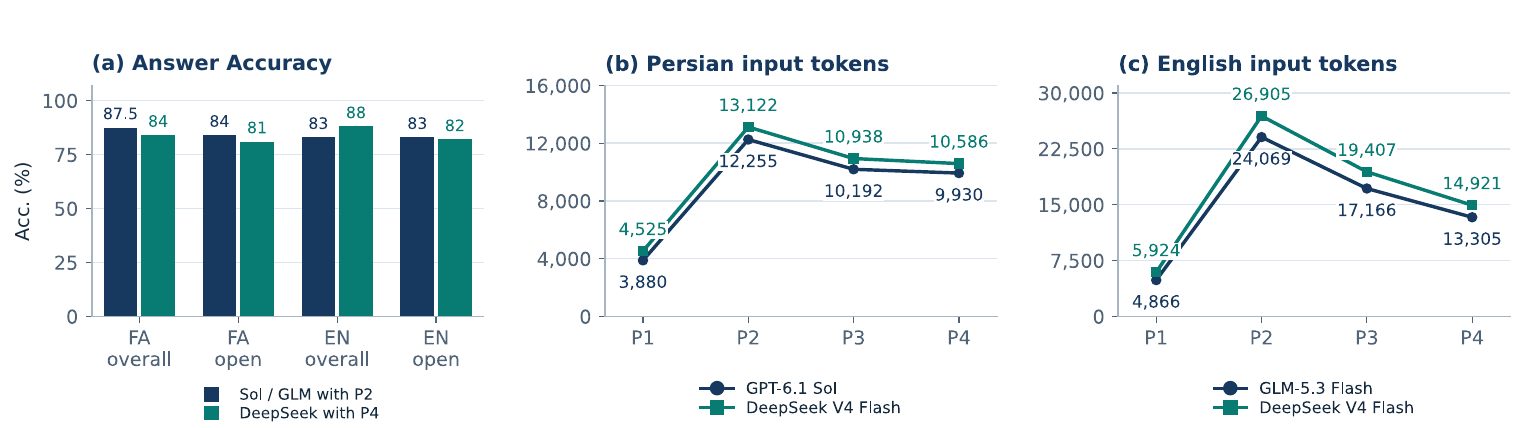}
\caption{(a) Overall and open-answer Acc. for P4 DeepSeek V4 Flash versus the higher-scoring P2
answerers. (b, c) Mean answering input tokens per question across P1--P4 in Persian and English.}
\label{fig:accuracy-and-tokens}
\end{figure}

\subsection{Model-Call Cost and Latency Across Pipelines}
\label{sec:efficiency}

\begin{figure}[H]
\centering
\includegraphics[width=.95\linewidth]{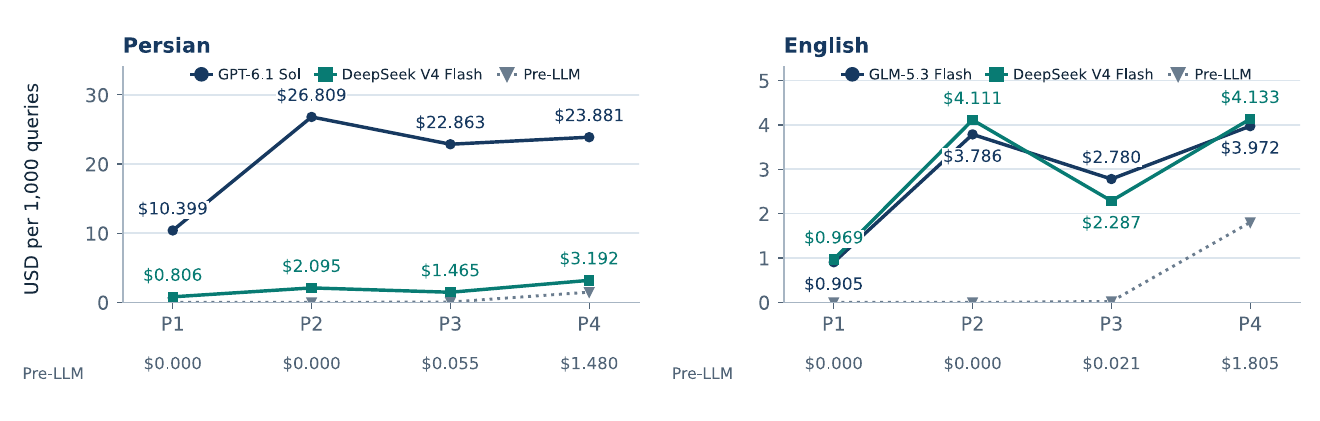}
\caption{Model-call cost per 1,000 questions in US dollars. Calls made before answering have the same cost for all answer models within each corpus and pipeline.}
\label{fig:model-call-cost}
\end{figure}

P3 sent fewer input tokens to the answer model than P2. The savings from the
shorter prompts exceeded the cost of the routing call. P4 shortened answer prompts
further. For DeepSeek in Persian, the answering call itself cost more under P4
because fewer input tokens qualified for cache discounts
(\figref[b--c]{fig:accuracy-and-tokens}, \figref{fig:model-call-cost}).

P3 makes one model call to route the question before answering. P4 adds a ranking
call that takes about a second. The timing figures add the time of the model calls
at each stage and exclude local retrieval and processing. P3 had the lowest
model-call cost among the graph-expanded pipelines for every model--corpus pair
we evaluated. Relative to P3, P4 increased both total model-call cost and estimated
latency.

\section{Discussion and Limitations}
\label{sec:limitations}

An insurance question may require a coverage clause together with an exception or
a benefit schedule. P2 supplied complete annotated evidence sets more often than P1 in both corpora, alongside higher answer accuracy and lower PPR. The aggregate results do not establish how much of the accuracy gain came from the increase in CER. P2 changed
both the evidence and the amount of text the answer model received. To isolate
the effect of the graph links, a follow-up experiment could hold the starting
passages and token budget fixed and compare graph-linked passages with additional
passages selected by ordinary search.

Branch routing helps when policies in different branches use similar language.
When the router chooses the correct branch, relevant passages face less competition
from other branches. When it chooses the wrong branch with high confidence, relevant
passages can be excluded before ranking. P3 searches the full corpus for
low-confidence questions. Testing the 0.95 threshold on new documents and questions
would show how well it transfers beyond this benchmark.

P4 sent shorter prompts to the answer model, but the selector first had to read
and score a larger pool of evidence. The extra call improved Acc. for the
selected English model, while the selected Persian model stayed at 93.0\%.
Because P4 increased the candidate pool and changed which units were retained,
the results reflect both changes. Holding the pool and the number of retained
units fixed would help isolate the effect of reranking.

The two corpora differ in jurisdiction, product scope, and document type. They
also use different embedding and answer models. Performance differences between
the corpora therefore reflect several factors alongside language. The benchmark
informed the choice of models and pipeline settings, so a held-out evaluation
would help establish how well those choices generalize. The reported costs cover
model calls. Maintaining reviewed links as policies change would add a separate
cost in practice. For open-ended questions, Answer Accuracy depends on judgments
of whether each response satisfies the reference answer and its required elements.
Inter-grader agreement remains unmeasured.

\section{Conclusion}
\label{sec:conclusion}

This paper examined how graph expansion, branch routing, and evidence
reranking affect retrieval, answer accuracy, and cost in Persian and
English insurance question answering. Expanding five passages through
the evidence graph yielded higher answer accuracy than retrieving ten
standalone passages. The largest gains were on human-written open-answer
questions, averaging 36 percentage points in Persian and 48 in English.
Complete Evidence Recall (CER) rose by 28.5 and 28.0 percentage points,
respectively, while Primary Passage Recall (PPR) declined in both corpora.

Branch routing improved both retrieval metrics and reduced total
model-call cost relative to graph expansion alone. Reranking shortened
prompts and improved accuracy for the selected English model, with higher
total cost in both corpora. In Persian, DeepSeek V4 Flash with reranked
evidence achieved 84.0\% accuracy, within 3.5 percentage points of
GPT-6.1 Sol with graph expansion alone, at 88.1\% lower model-call cost.
These findings support evaluating evidence retrieval, answer accuracy,
and total model-call cost jointly.

\bibliographystyle{unsrtnat}
\bibliography{references}

\end{document}